\documentclass[sigconf, nonacm]{acmart}

\usepackage{pvldb}

\usepackage{booktabs}
\usepackage{multirow}
\usepackage{tikz}
\usetikzlibrary{positioning,arrows.meta,fit,calc,shapes.misc,shapes.geometric,backgrounds}

\begin{document}
\title{Explaining Large Entities in Entity Matching}

\author{Muhammed Abdul Majeed Ameen, Balaji Ganesan, Abhishek Seth,\\ Devbrat Sharma, Avirup Saha, Somashekar Naganna}
\affiliation{%
  \institution{IBM Software}
  \city{Bengaluru}
  \country{India}}
\email{muhammed.abdul.majeed.ameen@ibm.com, bganesa1@in.ibm.com, aseth011@in.ibm.com,\\ devbrat.sharma@ibm.com, avirup.saha2@ibm.com, soma.shekar@ibm.com}

\begin{abstract}
Entity matching decides which records describe the same real-world entity. Matchers link records transitively, so one wrong link can merge two organisations into one large entity that a data steward must explain. We cast this as a counterfactual question, namely which small set of shared values would have to be absent for the entity to fall apart into consistent parts, and we check each explanation by hiding those values from the matcher. Our explainer, LEX-CF, reports the values on the weakest cut of the matcher's links, weighed by counting the fields two records agree on, by querying the matcher or by a graph neural network. On seeded copy errors, chained over-merges and the matcher's own over-merges, with a rule matcher and a learned matcher on synthetic and public data, counting is the most robust choice, querying costs far more without gains, and the graph neural network is the most accurate on synthetic data but transfers poorly. A strong LLM groups records better than either explainer but cites only part of the evidence, and our check makes the values it cites reproduce its split, at some cost in accuracy. The matcher's own over-merges, which mostly hide a single record, remain hard for every method we test.
\end{abstract}

\maketitle

\pagestyle{plain}

\begin{figure}[t]
\centering
\definecolor{lexblue}{HTML}{2F6DB5}
\definecolor{lexteal}{HTML}{1C8C7E}
\definecolor{lexslate}{HTML}{55606E}
\definecolor{lexorange}{HTML}{E07B24}
\definecolor{lexgreen}{HTML}{3A9A3F}
\definecolor{lexpurple}{HTML}{7A55B0}
\definecolor{lexred}{HTML}{D23B3B}
\begin{tikzpicture}[
  font=\sffamily\footnotesize,
  box/.style={rounded corners=3pt, align=center, minimum height=8mm, inner sep=2pt, line width=0.8pt},
  core/.style={box, draw=lexblue, fill=lexblue!12, text=lexblue!60!black, font=\sffamily\footnotesize\bfseries},
  mat/.style={box, draw=lexslate, fill=lexslate!12, text=lexslate!70!black, font=\sffamily\footnotesize\bfseries},
  svc/.style={box, draw=lexteal, fill=white, text=lexteal!60!black, font=\sffamily\footnotesize\bfseries, minimum width=18mm},
  arr/.style={-{Latex[length=1.8mm, width=1.4mm]}, line width=0.7pt, lexslate!80},
  lab/.style={font=\sffamily\scriptsize, align=center, text=lexslate!90!black, inner sep=1pt},
  rec/.style={circle, minimum size=1.9mm, inner sep=0, line width=0.4pt}
]
\begin{scope}[shift={(0.3,0.08)}]
  \fill[lexblue] (0,0.27) circle (0.14);
  \fill[lexblue] (-0.27,-0.27) .. controls (-0.27,0.08) and (0.27,0.08) .. (0.27,-0.27) -- cycle;
\end{scope}
\node[lab, text=lexblue!60!black, font=\sffamily\scriptsize\bfseries] at (0.3,-0.42) {Steward};
\node[core, minimum width=14mm] (ui) at (1.9,0) {LEX UI};
\node[mat, minimum width=16mm] (em) at (4.6,0) {Entity\\matching};
\node[draw=lexslate, fill=lexslate!12, line width=0.8pt, cylinder, shape border rotate=90, aspect=0.25,
      minimum width=13mm, minimum height=9mm, text=lexslate!70!black, font=\sffamily\footnotesize\bfseries] (st) at (7.4,0) {Store};
\draw[arr] (0.62,0) -- (ui.west);
\draw[arr] ([yshift=1.6mm]ui.east) -- node[lab, above] {REST} ([yshift=1.6mm]em.west);
\draw[arr] ([yshift=-1.6mm]em.west) -- node[lab, below] {entities} ([yshift=-1.6mm]ui.east);
\draw[arr] (em.east) -- node[lab, above] {entities} (st.west);

\node[svc] (cl)  at (4.6,-1.9) {Clustering};
\node[svc] (gnn) at (7.2,-1.9) {GNN entity\\matching};
\node[svc] (an)  at (4.6,-3.0) {Anomaly\\detection};
\node[svc] (ex)  at (7.2,-3.0) {Explainer};
\begin{scope}[on background layer]
  \node[fit=(cl)(gnn)(an)(ex), inner xsep=2.2mm, inner ysep=2.8mm, rounded corners=6pt,
        fill=lexteal!10, draw=lexteal!60, line width=0.6pt] (svcbox) {};
\end{scope}
\node[anchor=south west, inner sep=1pt, font=\sffamily\scriptsize\bfseries, text=lexteal!70!black]
  at ([yshift=0.5mm]svcbox.north west) {EXPLANATION SERVICES};
\draw[arr, lexteal] ([yshift=1.2mm]cl.east) -- ([yshift=1.2mm]gnn.west);
\draw[arr, lexteal] ([yshift=-1.2mm]gnn.west) -- ([yshift=-1.2mm]cl.east);
\draw[arr, lexteal] (gnn.south) -- node[lab, right] {pairs} (ex.north);
\draw[arr, lexteal] (ex.north west) -- (cl.south east);
\draw[arr, lexteal] (cl.south) -- (an.north);
\draw[arr] ([xshift=-3mm]st.south |- svcbox.north) -- node[lab, left] {request} ([xshift=-3mm]st.south);
\draw[arr] ([xshift=3mm]st.south) -- node[lab, right] {scores} ([xshift=3mm]st.south |- svcbox.north);

\node[fit={(0.05,-3.8) (8.1,-5.95)}, inner sep=0, rounded corners=6pt, fill=lexblue!5, draw=lexblue!35, line width=0.6pt] (ent) {};
\coordinate (L) at (1.15,-4.95);
\foreach \n/\x/\y in {a/-0.55/0.35, b/-0.15/0.55, c/0.3/0.45, d/0.6/0.1, e/-0.6/-0.1, f/-0.2/0.1,
                      g/0.2/-0.15, h/0.55/-0.4, i/-0.4/-0.5, j/0.05/-0.55, k/-0.05/-0.2}
  \coordinate (L\n) at ($(L)+(\x,\y)$);
\foreach \u/\v in {a/b, b/c, a/f, b/f, c/d, f/g, c/g, d/h, e/f, e/i, i/j, j/k, k/g, g/h, f/k, i/k, d/g}
  \draw[lexslate!45, line width=0.5pt] (L\u) -- (L\v);
\foreach \n/\x/\y in {a/-0.55/0.35, b/-0.15/0.55, c/0.3/0.45, d/0.6/0.1, e/-0.6/-0.1, f/-0.2/0.1,
                      g/0.2/-0.15, h/0.55/-0.4, i/-0.4/-0.5, j/0.05/-0.55, k/-0.05/-0.2}
  \node[rec, fill=lexslate!60, draw=white] at ($(L)+(\x,\y)$) {};
\node[lab, font=\sffamily\scriptsize\bfseries] at ($(L)+(0,-0.85)$) {a large entity};

\draw[-{Latex[length=2.6mm, width=2.4mm]}, line width=2.2pt, lexblue!45] (2.05,-4.95) -- (2.85,-4.95);

\begin{scope}
  \fill[lexorange!20] (3.75,-4.6) ellipse (0.5 and 0.33);
  \fill[lexgreen!20]  (5.45,-4.75) ellipse (0.72 and 0.4);
  \fill[lexpurple!20] (7.25,-4.6) ellipse (0.5 and 0.33);
\end{scope}
\foreach \x/\y in {3.5/-4.53, 3.82/-4.43, 3.95/-4.73}
  \node[rec, fill=lexorange, draw=white] at (\x,\y) {};
\foreach \x/\y in {5.0/-4.67, 5.35/-4.49, 5.7/-4.63, 5.45/-4.95, 5.88/-4.9}
  \node[rec, fill=lexgreen, draw=white] at (\x,\y) {};
\foreach \x/\y in {7.02/-4.53, 7.35/-4.43, 7.45/-4.73}
  \node[rec, fill=lexpurple, draw=white] at (\x,\y) {};
\draw[lexslate!50, line width=0.5pt, dashed] (4.25,-4.63) -- (4.73,-4.68);
\draw[lexslate!50, line width=0.5pt, dashed] (6.17,-4.7) -- (6.75,-4.63);
\node[lab, text=lexorange!80!black, font=\sffamily\scriptsize\bfseries] at (3.75,-4.08) {city};
\node[lab, text=lexgreen!55!black, font=\sffamily\scriptsize\bfseries] at (5.45,-5.37) {last name, phone, user agent};
\node[rec, fill=lexred, draw=white] at (7.1,-5.25) {};
\node[rec, fill=lexred, draw=white] at (7.37,-5.35) {};
\draw[lexred, line width=0.6pt, dashed] (7.24,-5.3) ellipse (0.3 and 0.19);
\node[lab, text=lexred!80!black, font=\sffamily\scriptsize\bfseries] at (7.24,-5.67) {anomalies};

\draw[arr] ([xshift=-3mm]ui.south) -- node[lab, left, pos=0.4] {a large\\entity} ([xshift=-3mm]ui.south |- ent.north);
\draw[arr] ([xshift=3mm]ui.south |- ent.north) -- node[lab, right, pos=0.6] {groups} ([xshift=3mm]ui.south);
\draw[arr, lexteal] (svcbox.south -| an) -- (an |- ent.north);
\end{tikzpicture}
\caption{The LEX system around an entity matching service, with the explanation services that group the records of a large entity and flag anomalous groups for a steward.}
\Description{A steward uses the LEX interface, which calls the entity matching service over REST. The matching service writes entities to a store. Explanation services for GNN matching, an explainer, clustering and anomaly detection read pairwise scores from the store and return clusters and anomalies of a large entity to the interface.}
\label{fig:system}
\end{figure}
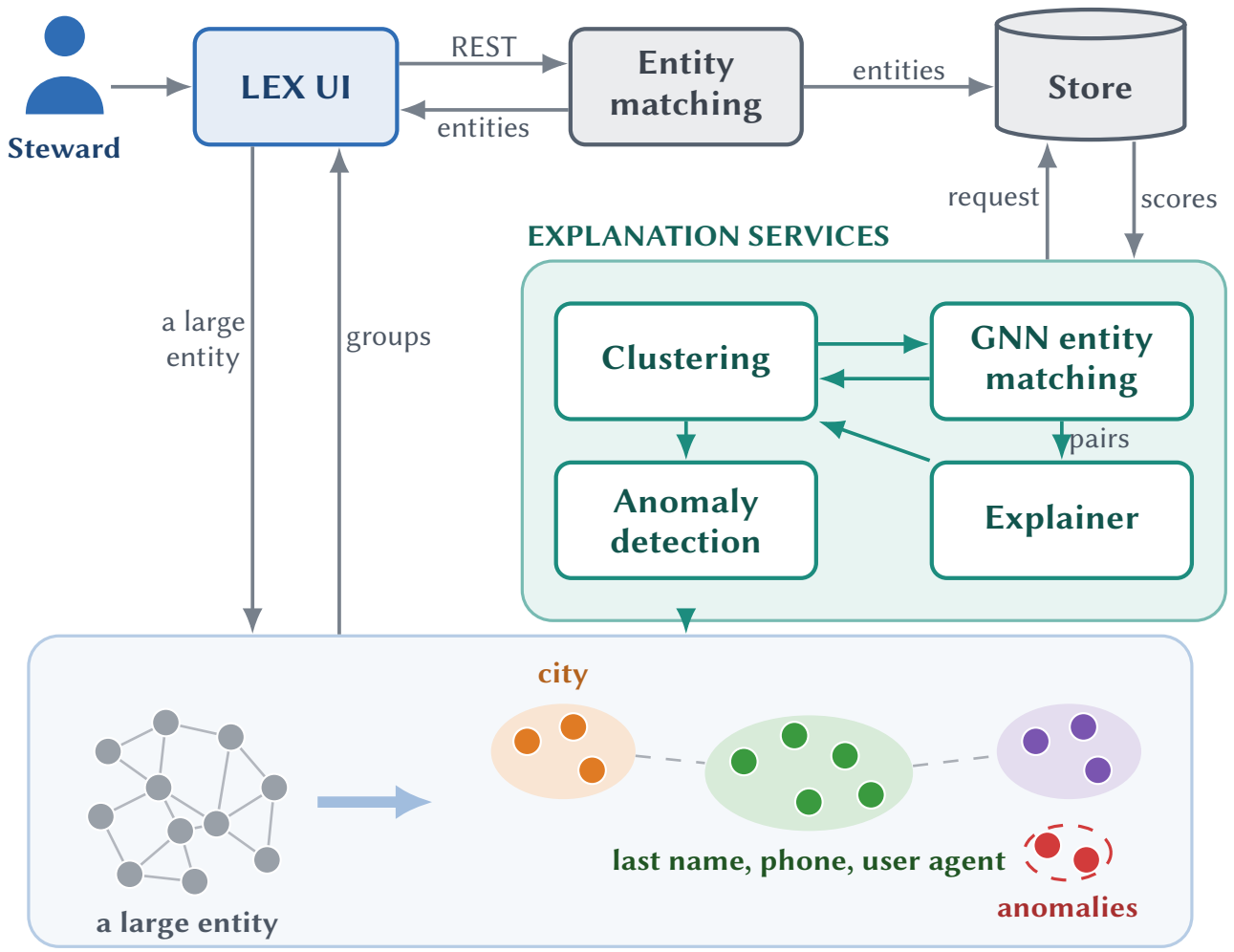

\section{Introduction}
\label{sec:introduction}
Entity matching refers to the task of deciding whether records from one or more sources describe the same real-world entity, and it underlies master data management, customer analytics, the integration of knowledge bases and the analysis of user and entity behaviour in cloud applications \cite{fellegi1969theory,christen2012data,getoor2012entity,christophides2021overview,oberhofer2014beyond,yan2020entity}. At industrial scale a matcher compares records within buckets that share a key and links them transitively, so that if record A matches record B and record B matches record C, all three become one entity \cite{papadakis2012blocking,whang2009entity}. Transitive linking recovers matches that no single comparison finds, but one wrong link joins both sides into one entity \cite{pavani2026erpractice}.

The outcome is a large entity, with many more records than the steward expects, often formed by two or more real organisations that happen to share a value such as a phone number, a tax identifier or a fragment of an address. Data stewards are responsible for these entities, and before they unlink records they need to know why the entity grew. Showing a whole entity of dozens of records does not help, and in production the matcher is usually a proprietary system whose internals the explanation can neither read nor change.

In systems that serve many cloud applications, an entity can gather records from many locations and devices, since people and automated agents reach the applications with shared enterprise accounts and keys, and in our experiments a learned matcher merges more than five thousand MusicBrainz records into one entity. A steward or a security analyst has to approve a split or an action on an account, so an explanation must be one that a person can check. None of our experiments use real personal data or customer data.

Our system, LEX, runs as a set of microservices next to an industrial entity matching service, and it was included in IBM Match 360 as a technology preview (Section~\ref{sec:system}). Its grouping service explains a large entity by grouping its records on important features, such as those found by explaining a graph neural network (GNN) trained on the matcher's links, and it flags groups of anomalous records with an isolation forest so that a steward can unlink them in one operation. Grouping shows the structure of an entity but not which link merged two organisations or what the steward should change. Work on explaining models, graph models included, has moved towards counterfactual explanations, which state the smallest change that would alter a prediction \cite{wachter2017counterfactual,mothilal2020explaining,lucic2022cf}, and towards large language models (LLMs) that describe explanations in plain language, whose faithfulness is an open question \cite{jacovi2020towards,turpin2023language}.

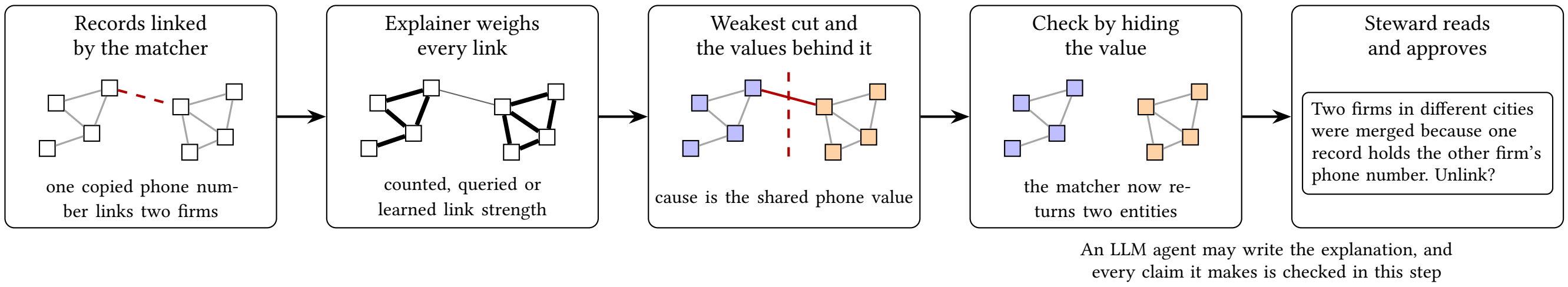
\begin{figure*}[t]
\centering
\begin{tikzpicture}[
  font=\footnotesize,
  box/.style={draw, rounded corners=3pt, minimum height=2.5cm, minimum width=3.05cm, align=center, inner sep=3pt},
  rec/.style={draw, fill=#1, minimum size=5pt, inner sep=0pt},
  arr/.style={-{Stealth[length=6pt]}, thick},
  lk/.style={gray!70, line width=0.6pt}]
\node[box] (p1) at (0,0) {};
\node[anchor=north, align=center] at (p1.north) {Records linked\\by the matcher};
\foreach \i/\x/\y in {1/-0.95/-0.15, 2/-0.55/-0.55, 3/-1.05/-0.75, 4/-0.35/0.05, 5/0.45/-0.2, 6/0.95/-0.6, 7/0.55/-0.8, 8/1.05/0.0}
  \node[rec=white] (a\i) at ($(p1)+(\x,{0.85*\y+0.28})$) {};
\draw[lk] (a1)--(a2) (a2)--(a3) (a1)--(a4) (a4)--(a2) (a5)--(a6) (a6)--(a7) (a5)--(a8) (a8)--(a6) (a7)--(a5);
\draw[lk, dashed, red!70!black, thick] (a4)--(a5);
\node[align=center, text width=2.9cm] at ($(p1)+(0,-0.92)$) {\scriptsize one copied phone number links two firms};
\node[box, right=0.55cm of p1] (p2) {};
\node[anchor=north, align=center] at (p2.north) {Explainer weighs\\every link};
\foreach \i/\x/\y in {1/-0.95/-0.15, 2/-0.55/-0.55, 3/-1.05/-0.75, 4/-0.35/0.05, 5/0.45/-0.2, 6/0.95/-0.6, 7/0.55/-0.8, 8/1.05/0.0}
  \node[rec=white] (b\i) at ($(p2)+(\x,{0.85*\y+0.28})$) {};
\draw[black, line width=1.4pt] (b1)--(b2) (b2)--(b3) (b1)--(b4) (b4)--(b2) (b5)--(b6) (b6)--(b7) (b5)--(b8) (b8)--(b6) (b7)--(b5);
\draw[black!60, line width=0.4pt] (b4)--(b5);
\node[align=center, text width=2.9cm] at ($(p2)+(0,-0.92)$) {\scriptsize counted, queried or learned link strength};
\node[box, right=0.55cm of p2] (p3) {};
\node[anchor=north, align=center] at (p3.north) {Weakest cut and\\the values behind it};
\foreach \i/\x/\y in {1/-0.95/-0.15, 2/-0.55/-0.55, 3/-1.05/-0.75, 4/-0.35/0.05}
  \node[rec=blue!25] (c\i) at ($(p3)+(\x,{0.85*\y+0.28})$) {};
\foreach \i/\x/\y in {5/0.45/-0.2, 6/0.95/-0.6, 7/0.55/-0.8, 8/1.05/0.0}
  \node[rec=orange!35] (c\i) at ($(p3)+(\x,{0.85*\y+0.28})$) {};
\draw[lk] (c1)--(c2) (c2)--(c3) (c1)--(c4) (c4)--(c2) (c5)--(c6) (c6)--(c7) (c5)--(c8) (c8)--(c6) (c7)--(c5);
\draw[red!70!black, thick] (c4)--(c5);
\draw[red!70!black, dashed, thick] ($(p3)+(0.05,0.5)$)--($(p3)+(0.05,-0.5)$);
\node[align=center, text width=2.9cm] at ($(p3)+(0,-0.92)$) {\scriptsize cause is the shared phone value};
\node[box, right=0.55cm of p3] (p4) {};
\node[anchor=north, align=center] at (p4.north) {Check by hiding\\the value};
\foreach \i/\x/\y in {1/-0.95/-0.15, 2/-0.55/-0.55, 3/-1.05/-0.75, 4/-0.35/0.05}
  \node[rec=blue!25] (d\i) at ($(p4)+(\x,{0.85*\y+0.28})$) {};
\foreach \i/\x/\y in {5/0.45/-0.2, 6/0.95/-0.6, 7/0.55/-0.8, 8/1.05/0.0}
  \node[rec=orange!35] (d\i) at ($(p4)+(\x,{0.85*\y+0.28})$) {};
\draw[lk] (d1)--(d2) (d2)--(d3) (d1)--(d4) (d4)--(d2) (d5)--(d6) (d6)--(d7) (d5)--(d8) (d8)--(d6) (d7)--(d5);
\node[align=center, text width=2.9cm] at ($(p4)+(0,-0.92)$) {\scriptsize the matcher now returns two entities};
\node[box, right=0.55cm of p4] (p5) {};
\node[anchor=north, align=center] at (p5.north) {Steward reads\\and approves};
\node[draw, rounded corners=2pt, align=left, text width=2.6cm, font=\scriptsize] at ($(p5)+(0,-0.3)$)
 {Two firms in different cities were merged because one record holds the other firm's phone number. Unlink?};
\foreach \a/\b in {p1/p2, p2/p3, p3/p4, p4/p5} \draw[arr] (\a.east)--(\b.west);
\node[font=\scriptsize, align=center, text width=6.4cm] at ($(p4.south)!0.5!(p5.south)+(0,-0.38)$) {An LLM agent may write the explanation, and every claim it makes is checked in this step};
\end{tikzpicture}
\caption{Large entity explanation with counterfactual cuts. The matcher links records transitively into one large entity, an explainer finds the weakest cut and the shared values behind it, a perturbation check confirms that hiding those values splits the entity, and a data steward approves the unlink.}
\Description{Five panels from left to right. Records linked by a matcher, the same graph with link weights, the weakest cut highlighted with the shared phone value, the two entities after hiding that value, and a text box addressed to a data steward.}
\label{fig:overview}
\end{figure*}

In this paper, we study large entity explanation through the lens of counterfactual cuts. We interpret an explanation of a large entity as a small set of shared values whose removal from the matcher's view would split the entity into internally consistent parts, and we verify every explanation by hiding those values from the matcher and checking that the entity does split. Figure~\ref{fig:overview} shows the approach.

Our contributions are summarised as follows.
\begin{itemize}
\item We formulate large entity explanation as a counterfactual question about the links that hold an entity together, with a check that any explanation can be held to.
\item We propose LEX-CF, a cut search over the matcher's links, and we compare three ways of weighing links, by counting agreeing fields, by querying the matcher and by a GNN over records and their values.
\item We evaluate on seeded copy errors of three kinds, on large over-merges built from chains of copy errors, and on the matcher's own over-merges, with a rule matcher and a learned matcher, on a synthetic dataset and two public datasets, against grouping, anomaly detection and community detection.
\item We show how the explainers fit the LEX system and its deployment designs, since the cut search needs only the records and links that the matching service already stores.
\item We study an LLM agent whose claims are verified by perturbation, with a proprietary and an open model.
\end{itemize}

\section{Related Work}
\label{sec:related}
\textbf{Clustering for entity resolution.} Entity resolution systems group matched records through the transitive closure of pairwise matches or with clustering schemes that trade recall against the risk of merging distinct entities \cite{hassanzadeh2009framework,saeedi2017comparative,draisbach2019transforming}. Cluster repair methods split or merge clusters using link features \cite{saeedi2018using}, incremental record linkage revises clusters as records arrive \cite{gruenheid2014incremental}, graph-based resolution of complex entities uses the relations between records \cite{kirielle2023unsupervised}, and GraLMatch removes likely false links from the match graph of multi-source company records before grouping them \cite{pardo2025gralmatch}. TransClean cuts links from a component where the matcher rejects pairs that its own matches imply \cite{demeerpardo2025transclean}, GraphCR repairs clusters with a classifier over graph metrics trained by active learning \cite{christen2025graphcr}, and MAG-GCN scores how inconsistent a cluster is with a GNN, which helps choose clusters to review but proposes no split \cite{barton2021inconsistent}. Blocking restricts comparisons to records that share a key and scales matching to large and heterogeneous data \cite{papadakis2012blocking,papadakis2013meta,efthymiou2015parallel,whang2009entity}, and benchmarks such as WDC Products evaluate the pairwise matchers themselves \cite{peeters2024wdc}. These methods decide how records are grouped, whereas we take the grouping as given, explain which links made a group large, and check each explanation against the matcher itself.

\textbf{Explaining entity matching.} EXPLAINER explains the decisions of entity resolution models \cite{ebaid2019explainer}, LEMON adapts local attribution to matching models \cite{barlaug2022lemon}, CERTA produces saliency and counterfactual explanations for a matched pair \cite{teofili2022certa}, and Minun searches for counterfactual explanations of single pairs and evaluates them \cite{wang2022minun}. Local surrogates such as LIME and SHAP explain single predictions \cite{ribeiro2016should,lundberg2017unified}, and a random forest trained on the predictions of a GNN matcher has been explained with Anchors \cite{ganesan2020explainable,ribeiro2018anchors}. Explaining clusters has been studied as a description problem \cite{davidson2018cluster} and through rules over knowledge graph embeddings \cite{gad2020excut}. The description problem needs tags that the clustering did not use, which master data rarely has left over, and the rules of ExCut target heterogeneous knowledge graphs, whereas master data forms a graph of records of one type. xEM shows stewards of a Customer 360 system the match graph of a whole entity and the pairwise evidence behind its links \cite{jaitly2023xem}. Like xEM, our explanations cover a whole entity, but they also propose a split and check it by replay.

\textbf{Perturbation and counterfactual explanations for graphs.} GNNExplainer learns soft masks over edges and features \cite{ying2019gnnexplainer}, PGExplainer trains a network to predict such masks \cite{luo2020parameterized}, SubgraphX scores subgraphs by their Shapley values \cite{yuan2021subgraphx}, and CF-GNNExplainer finds the smallest edge deletion that changes a prediction \cite{lucic2022cf}, and CF$^2$ and RCExplainer seek explanations that are both factual and counterfactual or robust to noise \cite{tan2022learning,bajaj2021robust}, as surveyed in \cite{yuan2023explainability,pradoromero2024survey}. Soft masks create inputs the model never saw in training, and many explainers do little better than random edges on fidelity tests \cite{amara2024ginxeval,agarwal2023evaluating}. We use hard perturbations throughout, where hiding one value can remove several links, and check each explanation against the matcher's entities rather than a GNN's score.

\textbf{LLMs for matching and explanation.} Matching systems \cite{konda2016magellan,wu2020zeroer}, deep networks \cite{mudgal2018deep}, GNNs over master data \cite{ganesan2020link}, pretrained language models and LLMs match entities with strong results \cite{li2020ditto,narayan2022can,peeters2025entity,fan2024batcher,wang2025match}, but LLM explanations may not reflect why a decision was made \cite{turpin2023language,lanham2023measuring,agarwal2024faithfulness,madsen2024self}. For entity resolution, LLM self-explanations are unstable and weakly faithful, and Ellmer uses them as priors to search for counterfactual explanations of single pairs \cite{teofili2026selfexplanations}. Agent designs interleave reasoning \cite{wei2022chain} with tool calls \cite{yao2023react}, so an LLM can propose an explanation that a tool then checks. Our agent follows this pattern and leaves any split to a human steward.

\section{Problem Formulation}
\label{sec:problem}
We consider records with fields such as an address, a phone number or a title. A matcher $m$ decides for two records $a$ and $b$ whether they match, and we can only query it. Records that match are linked, and an entity is a connected component of the resulting link graph. We write $E$ for a large entity and $G_E$ for the graph of the matcher's links among its records. Two linked records share one or more values, and we call a pair of a field and a value that both records hold a piece of evidence for the link. Hiding a piece of evidence means removing its value from one record before matching.

\textbf{Counterfactual explanation of a large entity.} An explanation of $E$ is a partition of $E$ into parts $P_1, \dots, P_k$ together with a set of evidence $X$, such that hiding $X$ from the matcher and recomputing the entities separates every pair of parts. The explanation is verified when this holds, which a finer split also satisfies, and it shows that hiding $X$ suffices, not that $X$ is necessary or wrong. It is useful when $X$ is small and the parts are internally consistent. A steward then learns which values caused the merge and what to unlink.

\textbf{Assumption.} We assume that a wrong merge is caused by a small amount of evidence relative to the evidence that holds each true entity together. This holds for copy mistakes, since a true entity is usually supported by several agreeing fields across many records, and it fails when two organisations genuinely share most of their values, a case that we return to in the results of Section~\ref{sec:results}.

\section{Method}
\label{sec:method}
LEX-CF builds the link graph $G_E$ of a large entity, gives every link a weight, and searches for weak cuts. We first describe three link weights and then the cut search, verification and the LLM agent.

\subsection{Link weights}
\textbf{Counted.} The counted weight of a link is the number of fields that the two records agree on and that the matcher could use to link them. It needs only the two records and the link between them.

\textbf{Queried.} The queried weight is the size of the smallest set of shared fields whose removal makes the matcher reject the pair. LEX-CF tries subsets of up to four shared fields in order of size and asks the matcher each time, which is cheap since two records share at most a handful of fields. A link that survives every such subset gets a weight of five and cites all its shared fields. This weight treats the matcher as a black box and measures how robust a link is from the matcher's own point of view. With a rule that links records when any strong field agrees, the queried weight equals the counted one.

Both weights add 0.25 for each agreeing field that the matcher does not use on its own, such as the city in syn-orgs, a value that we set before running any experiment and kept fixed.

\textbf{Learned.} GNN-LEX builds a graph with one node per record, one node per distinct value and an edge from each record to each of its values, so that two records with the same phone number are two hops apart through the same node. Record nodes carry flags for missing fields, and value nodes carry their field type and a hashed identifier of the value. A two-layer graph convolutional network \cite{kipf2017semi} with 64 hidden units encodes the graph, and a small network scores a pair of records from the product and the absolute difference of their embeddings. We train it for 40 epochs with Adam at a learning rate of 0.005 on graphs that no evaluation case uses, with pairs from the same entity as positives and pairs from different entities in the same graph as negatives, at most 300 of each per graph. The weight of a link is the GNN's probability that its two records belong together. For each link across a cut, GNN-LEX removes the edges from the two records to each shared value in turn and reports the value whose removal lowers the score most.

\subsection{Cut search}
Given weighted links, we look for the cut of $G_E$ with the lowest conductance, which is the total weight across the cut divided by the smaller of the total weights on either side \cite{shi2000normalized}. Conductance prefers cuts that are both weak and balanced, so a single record attached by one weak link does not produce a low value when the rest of its entity is strongly connected. The search is a heuristic that proposes candidate cuts and does not guarantee the lowest conductance over all partitions. Candidate cuts come from a sweep over the second eigenvector of the normalised Laplacian \cite{chung1997spectral,vonluxburg2007tutorial} and from a global minimum cut \cite{stoer1997simple}. We accept the best candidate when its conductance is below a threshold $\tau$ and both sides hold at least two records, and the search recurses on each side up to a depth of four. When the part being cut holds more than 300 records, the sweep uses a sparse eigenvector and computes the conductance of every prefix in one pass over the links, and it skips the global minimum cut, which is too slow at that size. For the large over-merges we compare only candidate pairs, which yields the same links, and lift the depth limit of four. The evidence across every accepted cut forms the explanation $X$, and the sides of the accepted cuts form the parts that a data steward then reviews.

\subsection{Verification and the LLM agent}
Each claim of the form ``records $a$ and $b$ are linked because they share this value'' is checked by hiding the value on both records and querying the matcher on that pair. The whole explanation is checked by hiding each cited value on the record of its link that lies in the smaller proposed part and rerunning the matcher end to end on the records of the entity, with blocking frequencies counted within the entity, so the check is a local replay. The rerun repeats blocking, so pairs rejected before are compared again, and the split is reproduced when no new entity spans two proposed parts, even if a part breaks up further. The claim check thus tests two-sided edits, the entity check one-sided ones. The agent shows an LLM the records as a table and asks for a JSON answer with a decision to split or keep, a grouping, claims and a short explanation for the steward. In the full agent the LLM also receives the weakest cuts found by LEX-CF. When a check fails, the agent returns the failed claims to the LLM once and asks for a revision, and a split that still fails is reported to the steward as unverified. We compare an LLM alone, an LLM with the verification loop, and the full agent.

\section{The LEX System}
\label{sec:system}

Figure~\ref{fig:system} shows the LEX system. A steward opens a large entity in the LEX interface, which fetches the records of the entity from the entity matching service through a REST interface. The matching service writes its entities and pairwise matching scores to a store. The explanation services read the records and scores of the entity, group its records, flag anomalous groups and return the groups to the interface, where the steward can unlink a group at once.

The grouping service ranks the fields of an entity by importance. One design trains a GNN on the matcher's output to predict same-as links between records \cite{ganesan2020link}, explains its predictions for a random 10\% of the records with GNNExplainer \cite{ying2019gnnexplainer} and aggregates the feature masks into a ranking. The records are grouped on the top features, each group is described by features found only in its records, and groups that an isolation forest finds anomalous are offered for unlinking. In production, the important features come from the weights of the probabilistic matching engine and from historical knowledge, and grouping is a simple group-by over those features.

We considered three designs, namely heuristics added as end points to the existing Java microservice for entity matching, GNN matching, PGExplainer \cite{luo2020parameterized} and grouping as PyTorch models in containers behind a Python REST interface, and a cloud platform that trains and serves the models for LEX. The microservice design was implemented and runs on the cloud without a GPU.

LEX-CF fits the microservice design. With counted weights it needs only the records and links that the store already holds, it runs on a CPU in milliseconds for entities of up to a hundred records and in seconds for a thousand, and its claims are checked by calling the matching service, which LEX already does. GNN-LEX fits the containerized design. The LLM agent calls an external model, which needs the data handling controls of any service that reads master data, or an open model hosted inside the organisation. We evaluate the new explainers offline, on the benchmarks below.

\section{Experimental Setup}
\label{sec:setup}
\textbf{Datasets.} Table~\ref{tab:data} summarises the data. Syn-orgs is a synthetic dataset of business records, built for LEX, whose entities represent branches of organisations, with records that are noisy copies with missing, truncated or misspelt values. Cora holds real citation records with real duplicates \cite{mccallum2000efficient}, and MusicBrainz holds real song records from five sources with generated duplicates \cite{saeedi2017comparative}. Text fields of the public datasets are split into tokens, so records share a value when they share a token. We split the entities of each public dataset, and the company names of syn-orgs, into training and test halves, train each learned part on the training half and report results on the test half, except for the main experiment and the LLM study described below, whose GNN is trained on blocks that no case uses.

\begin{table}[t]
\caption{The three datasets and the learned matcher on the candidate pairs of the test half of each.}
\label{tab:data}
\setlength{\tabcolsep}{3pt}
\begin{tabular}{lrrr}
\toprule
 & syn-orgs & Cora & MusicBrainz \\
\midrule
Records & 108,498 & 1,879 & 19,375 \\
True entities & 30,294 & 182 & 10,000 \\
Largest true entity & 1,009 & 238 & 5 \\
Fields & 6 & 6 & 6 \\
Sources & 1 & 1 & 5 \\
Duplicates & generated & real & generated \\
\midrule
\multicolumn{4}{l}{\textbf{Learned matcher on the test half}} \\
Pairwise precision & 0.999 & 0.937 & 0.520 \\
Pairwise recall & 0.972 & 0.983 & 0.984 \\
Own over-merges & 81 & 9 & 106 \\
Largest over-merge & 48 & 61 & 5,269 \\
\bottomrule
\end{tabular}
\end{table}

\textbf{Matchers.} The rule matcher links two syn-orgs records with the same company name when they agree on any of the address, phone number, tax identifier or DUNS number. The learned matcher is a logistic regression over three features per field, namely a conflict flag when both values are present but disjoint, the overlap of the two value sets and exact agreement, together with all pairwise products of these features, so that the influence of a field depends on which other fields agree. Candidate pairs share a value that at most 50 records hold, and the matcher is trained on candidate pairs and on random pairs of different entities. Table~\ref{tab:data} gives its pairwise quality over candidate pairs on the test halves. Both matchers are treated as black boxes by every explainer in our study.

\textbf{Seeded over-merges.} A seeded case takes two or three correct entities of the same company name or dataset, with three chained in some cases, and copies values from a record of one entity into a record of another, as a data entry error would, until the matcher merges them. The copied values are the known cause. In the added kind, used for the main syn-orgs experiment, a value is appended to a field, so it is visible next to the record's own value. In the one field and several fields kinds, the copied values overwrite one field or two to three fields of the record, so the error leaves no extra value behind. Each setting also has its own control entities, which are correct entities that an explainer should leave whole.

\textbf{Natural over-merges.} The matcher also merges some entities on its own, and we report these over-merges separately. The rule matcher makes 387 of them in the test half of syn-orgs, of which we explain a random 300, and Table~\ref{tab:data} gives the counts for the learned matcher. The main experiment and the LLM study instead build seeded cases from correct entities of 4 to 60 records across all of syn-orgs, with separate draws for development (98 cases) and test (297 of 300 drawn cases merge), and use a random half of the 844 over-merges that the rule matcher makes on all of syn-orgs. We ask for 300 one field and 150 several field cases per harder setting and keep every case the seeding finds, which for one field in Cora and MusicBrainz is fewer. In the other settings we explain every over-merge of up to 500 records, which leaves out only the largest MusicBrainz one, treated with the large over-merges in Section~\ref{sec:results}.

\textbf{Large over-merges.} The rule matcher splits the largest true entity of syn-orgs over 91 entities, and no correct entity it returns has more than 50 records, so we build large over-merges by chaining copy errors. A case places the records of between two and 64 correct entities of at least 10 records in one block, checks that the matcher keeps them apart, and then chains them with one copy error for each entity after the first, so that a record of each new entity takes one strong value of a record of an earlier one. Each entity stays linked within itself and the case forms one entity. Cases hold about 40 to about 1,200 records on average, and we build 20 cases per size and 10 of the largest size. The methods build the link graph from the pairs the matcher can link, which for the rule matcher equals comparing all pairs, and the cut search allows a depth of 64 instead of four, which would allow at most 16 parts in a case.

\textbf{Baselines.} We compare with the LEX grouping on address and postal code, with its isolation forest step \cite{liu2008isolation}, with DBSCAN on ordinal codes \cite{dbscan}, with Louvain community detection on the matcher's links \cite{blondel2008fast}, with removing every bridge of the link graph, with re-matching the records using GNN scores, and with LEX-CF when every link weighs the same. The LLM variants use a proprietary model, gpt-6.1-sol, and an open model, gpt-oss-120b \cite{openai2025gptoss}, accessed in December 2026 and run at a temperature of zero.

\textbf{Metrics and settings.} Exact recovery is the share of cases whose proposed parts equal the true entities, and ARI is their adjusted Rand index \cite{hubert1985comparing}. We also report how often the explanation cites a copied value, how often claims and splits survive the perturbation check, how often a control entity is split, and the number of matcher calls an explainer makes to build and weigh the link graph of a case, without the calls of the perturbation check, which reruns the matcher once on the entity. Intervals are 95\% paired bootstrap intervals \cite{efron1993bootstrap} over cases with 2,000 draws, and comparisons use a paired bootstrap test with the Holm correction \cite{holm1979simple}. Cora has few entities, so its seeded cases may share an entity and its intervals are wide yet understate the uncertainty. We chose $\tau$ once on a syn-orgs development split of 98 seeded cases and 100 controls, by maximising exact recovery plus the share of controls left whole, giving 0.4 for LEX-CF and 0.3 for GNN-LEX, kept elsewhere.

\section{Results}
\label{sec:results}
We first report the main syn-orgs experiment, then the harder settings, the LLM variants, the matcher's own over-merges, the cost of each method, the large over-merges and a worked example.

\begin{table*}[!t]
\centering
\caption{Explaining seeded over-merges on the test split, with exact recovery and its interval, agreement with the true entities, how often the copied value is cited, how often the control entities of this experiment are split, and matcher calls per case.}
\label{tab:main}
\begin{tabular}{lccccc}
\toprule
Method & Exact recovery (\%) & ARI (\%) & Cause cited (\%) & Correct entities split (\%) & Matcher calls \\
\midrule
GNN-LEX & 98.3 {\scriptsize [96.6, 99.7]} & 99.7 & 99.3 & 0.0 & 312 \\
GNN-LEX (matcher labels) & 99.0 {\scriptsize [97.6, 100.0]} & 99.8 & 100.0 & 0.0 & 312 \\
LEX-CF, counted & 92.6 {\scriptsize [89.6, 95.3]} & 98.6 & 97.6 & 0.0 & 312 \\
LEX-CF, queried & 92.6 {\scriptsize [89.6, 95.3]} & 98.6 & 97.6 & 0.0 & 3,225 \\
LEX-CF, equal links & 64.0 {\scriptsize [58.2, 69.4]} & 89.4 & 91.2 & 0.0 & 312 \\
GNN re-matching & 76.8 {\scriptsize [72.1, 81.5]} & 83.4 & n/a & 2.0 & 312 \\
Louvain & 67.0 {\scriptsize [61.6, 72.1]} & 92.3 & n/a & 0.7 & 312 \\
Graph bridges & 2.7 {\scriptsize [1.0, 4.7]} & 3.6 & 4.0 & 0.0 & 312 \\
Group-by (address) & 4.0 {\scriptsize [2.0, 6.4]} & 62.2 & n/a & 76.3 & 0 \\
Isolation forest & 0.7 {\scriptsize [0.0, 1.7]} & 15.8 & n/a & 96.3 & 0 \\
DBSCAN & 0.0 {\scriptsize [0.0, 0.0]} & 9.8 & n/a & 99.7 & 0 \\
\bottomrule
\end{tabular}
\end{table*}

\textbf{Explainers recover seeded over-merges under the rule matcher.} Table~\ref{tab:main} shows that GNN-LEX splits almost every seeded case of the added kind exactly into its true entities and cites the copied value, and that LEX-CF comes close behind. Under this matcher the counted and queried weights give the same splits and causes in every case, and the two rows differ only in the number of matcher calls. Neither explainer splits a control entity of this experiment. The GNN trained on the matcher's own entities performs as well as the one trained on verified entities, which means that GNN-LEX can be trained without labels from stewards. Every difference between GNN-LEX and the methods below it is significant after correction, except the difference to its own variant with matcher labels. When every link weighs the same, LEX-CF loses about a third of its exact recoveries. Louvain finds the right communities in many cases but often splits off extra records, and it names no cause. The LEX grouping, isolation forest and DBSCAN almost never recover the true entities and split most correct entities, since a correct entity contains records with missing or truncated addresses. Retraining GNN-LEX with two other seeds changes exact recovery by under one point, so the seed changes no conclusion we draw.

\begin{table*}[t]
\caption{Exact recovery of seeded over-merges across matchers, datasets and kinds of copy error, with the best method in each column in bold, and how often the two explainers cite a copied value.}
\label{tab:settings}
\setlength{\tabcolsep}{4pt}
\begin{tabular}{l c cc cc cc cc}
\toprule
 & \multicolumn{3}{c}{syn-orgs, rule matcher} & \multicolumn{2}{c}{syn-orgs, learned} & \multicolumn{2}{c}{Cora, learned} & \multicolumn{2}{c}{MusicBrainz, learned} \\
\cmidrule(lr){2-4}\cmidrule(lr){5-6}\cmidrule(lr){7-8}\cmidrule(lr){9-10}
Method & Added & One field & Several & One field & Several & One field & Several & One field & Several \\
\midrule
Cases & 297 & 300 & 150 & 300 & 150 & 113 & 150 & 207 & 150 \\
\midrule
GNN-LEX & \textbf{98.3} & \textbf{89.3} & \textbf{59.3} & 86.0 & \textbf{68.7} & 23.0 & 22.7 & 54.1 & 36.7 \\
LEX-CF, counted & 92.6 & 77.0 & 52.0 & \textbf{87.3} & 58.0 & \textbf{62.8} & \textbf{52.7} & \textbf{80.2} & 56.7 \\
LEX-CF, queried & 92.6 & 77.0 & 52.0 & 85.7 & 54.7 & 46.9 & 34.0 & 74.4 & 46.0 \\
LEX-CF, equal links & 64.0 & 36.7 & 22.0 & 63.7 & 42.7 & 40.7 & 25.3 & 59.4 & 42.0 \\
GNN re-matching & 76.8 & 70.3 & 35.3 & 65.3 & 48.7 & 8.0 & 8.7 & 25.1 & 17.3 \\
Louvain & 67.0 & 57.0 & 53.3 & 61.0 & 50.7 & 41.6 & 43.3 & 77.3 & \textbf{80.0} \\
Graph bridges & 2.7 & 1.0 & 0.7 & 9.0 & 9.3 & 4.4 & 0.7 & 4.8 & 3.3 \\
\midrule
\multicolumn{10}{l}{\textit{Cause cited (\%)}} \\
\quad GNN-LEX & 99.3 & 91.0 & 67.3 & 88.0 & 71.3 & 32.7 & 37.3 & 47.3 & 40.0 \\
\quad LEX-CF, counted & 97.6 & 80.7 & 60.0 & 89.7 & 63.3 & 86.7 & 66.7 & 80.7 & 58.7 \\
\bottomrule
\end{tabular}
\end{table*}

\textbf{Harder copy errors lower every method, and GNN-LEX stays ahead under the rule matcher.} Table~\ref{tab:settings} reports the harder settings. When the copied value overwrites a field instead of being added, GNN-LEX recovers 89.3\% of the cases, ahead of LEX-CF at 77.0\% with a significant difference, and when two or three fields are overwritten the three best methods drop to between 52\% and 60\%, where the differences between GNN-LEX, LEX-CF and Louvain are not significant. A copy of several fields makes the false link about as strong as the links inside each entity, which is the case our assumption excludes. Under the learned matcher the gap on syn-orgs closes, with GNN-LEX and counted LEX-CF level on single fields and GNN-LEX ahead on several fields but not significantly.

\begin{table}[t]
\caption{Matcher calls and running time per seeded over-merge in the harder settings, on a laptop CPU.}
\label{tab:cost}
\setlength{\tabcolsep}{3pt}
\begin{tabular}{l cccc}
\toprule
 & \multicolumn{2}{c}{syn-orgs} & & \\
\cmidrule(lr){2-3}
 & Rule & Learned & Cora & MusicBrainz \\
\midrule
\multicolumn{5}{l}{\textit{Mean matcher calls per case}} \\
\quad LEX-CF, counted & 117 & 138 & 138 & 13 \\
\quad LEX-CF, queried & 1,353 & 1,256 & 673 & 54 \\
\quad GNN-LEX & 117 & 138 & 138 & 13 \\
\quad Louvain & 117 & 138 & 138 & 13 \\
\multicolumn{5}{l}{\textit{Median time per case (ms)}} \\
\quad LEX-CF, counted & 2.3 & 3.2 & 8.3 & 1.9 \\
\quad LEX-CF, queried & 2.7 & 6.3 & 13.8 & 2.9 \\
\quad GNN-LEX & 15.8 & 14.6 & 73.3 & 15.7 \\
\quad Louvain & 0.9 & 1.5 & 3.3 & 1.3 \\
\bottomrule
\end{tabular}
\end{table}

\textbf{Counting agreements is at least as good as querying the matcher, at a fraction of the cost.} On seeded cases under the learned matcher the queried weight never beats the counted one. The two are level on syn-orgs, and counting is ahead by 15.9 points on single fields and 18.7 points on several fields in Cora and by 10.7 points on several fields in MusicBrainz, all significant after correction. The queried weight compresses the evidence. In Cora, 98\% of the links between true duplicates agree on three to six fields, yet 91\% of them break once one or two fields are hidden, so a link created by one or two copied fields looks almost as strong as a link between true duplicates. Counting agreements keeps that difference. On the seeded cases of Table~\ref{tab:cost} the queried weight also needs between four and twelve times as many matcher calls. We therefore recommend counted weights, and keep the queried weight to check that no link rests on one field alone. The bonus for agreeing fields that the matcher does not use matters less. Under the rule matcher, counted LEX-CF loses between one and seven points of exact recovery without it and gains between four and ten points with a bonus of one, so the value we fixed in advance is not the best one here, and no setting of the bonus splits a control entity.

\textbf{GNN-LEX transfers poorly to the public datasets.} On Cora and MusicBrainz GNN-LEX recovers between 23\% and 54\% of the cases and falls significantly behind counted LEX-CF in every column. It is trained on 300 neighbourhoods of up to 100 records from the training half of each dataset, which for Cora come from fewer than 100 entities, and token values give the GNN much weaker evidence than the identifiers of syn-orgs. Louvain is the strongest method on MusicBrainz with several overwritten fields, at 80.0\%, but it names no cause and splits more correct entities than the two explainers do in the other three settings of Table~\ref{tab:natural_real}.

\textbf{Explanations name the copied values.} The lower rows of Table~\ref{tab:settings} show that counted LEX-CF cites a copied value in between 59\% and 90\% of the cases across the harder settings and GNN-LEX in between 33\% and 91\%, while Louvain and re-matching cite nothing. Neither explainer splits more than one control entity of any harder setting (Table~\ref{tab:natural_real}). Under the rule matcher, hiding the values that LEX-CF cites returns exactly its proposed parts in 97\% to 98\% of its splits, and those of GNN-LEX in 53\% to 98\%. A LEX-CF explanation hides a median of two to three values on two to three records, and dropping any one of them almost never keeps the parts apart.

\begin{table*}[!t]
\centering
\caption{LLM variants against the two explainers on seeded over-merges, correct entities and the matcher's own over-merges, where every row of the last column uses the same subset of cases, with how often claims and splits survive the perturbation check.}
\label{tab:agent}
\setlength{\tabcolsep}{3pt}
\begin{tabular}{llcccccc}
\toprule
LLM & Variant & Exact (\%) & Cause (\%) & Claims hold (\%) & Split reproduced (\%) & Correct split (\%) & Natural exact (\%) \\
\midrule
gpt-6.1-sol & LLM alone & 100.0 {\scriptsize [100.0, 100.0]} & 100.0 & 98.2 & 64.3 & 0.0 & 24.0 \\
gpt-6.1-sol & With verification & 97.3 {\scriptsize [95.3, 99.0]} & 97.3 & 100.0 & 98.6 & 0.0 & 19.0 \\
gpt-6.1-sol & Full agent & 99.0 {\scriptsize [97.6, 100.0]} & 99.7 & 99.8 & 100.0 & 0.0 & 11.0 \\
gpt-oss-120b & LLM alone & 57.9 {\scriptsize [52.2, 63.6]} & 62.6 & 81.9 & 51.9 & 1.0 & 16.0 \\
gpt-oss-120b & With verification & 37.7 {\scriptsize [32.0, 43.4]} & 41.8 & 95.6 & 87.1 & 0.0 & 6.0 \\
gpt-oss-120b & Full agent & 79.8 {\scriptsize [75.1, 84.2]} & 82.5 & 98.9 & 98.8 & 0.0 & 10.0 \\
none & GNN-LEX & 98.3 {\scriptsize [96.6, 99.7]} & 99.3 & 99.2 & 99.0 & 0.0 & 5.0 \\
none & LEX-CF, counted & 92.6 {\scriptsize [89.6, 95.3]} & 97.6 & 94.8 & 100.0 & 0.0 & 7.0 \\
\bottomrule
\end{tabular}
\end{table*}

\textbf{Verification makes the values an LLM cites reproduce its split.} Table~\ref{tab:agent} compares the LLM variants with the two explainers. The LLMs saw the 297 seeded cases, the first 100 control entities and the first 100 of the matcher's own over-merges, and the natural column of the table reports the two explainers on the same 100 cases. Each LLM variant was run once, and the open model varies between identical calls. Given the records alone, gpt-6.1-sol groups every seeded case correctly and never splits a correct entity, although its lead over GNN-LEX is not significant after correction. Its explanations are less reliable than its groupings. Nearly every link it cites is real, but hiding all the values it cites reproduces its split in only about two thirds of the cases, since a copied value usually links one record to several records of the other firm and the LLM names only some of those links. Chains of three entities are the worst case, where hiding the cited values reproduces fewer than a third of its splits. The verification loop returns the failed claims to the LLM, which then adds the missing links, and almost every split it proposes is reproduced afterwards, at the price of a few seeded cases that the revision groups wrongly. The full agent, which also sees the cuts of LEX-CF, reproduces every split it makes and misses the copied value in only one of the 297 seeded cases.

The open model gpt-oss-120b is much weaker on its own. It recovers about three in five seeded cases, its claims fail the check far more often, and hiding its cited values reproduces only about half of its splits. With the verification loop alone it recovers about three in eight. It withdrew a split after a failed check in 80 of the 297 cases, and in 48 cases that it split correctly when asked alone its first answer already kept the entity whole, since its answers vary between identical calls even at temperature zero. Given the cuts and the verification loop, it recovers about four in five cases and its splits are almost always reproduced. On the matcher's own over-merges, both LLMs alone split more often than the explainers and recover more of the true entities, but a large share of the claims they make there fail the check. With verification, gpt-6.1-sol still recovers 19 of the 100, every one with a split that passes the check, against 7 for LEX-CF, while gpt-oss-120b recovers 6. A steward can therefore trust an LLM explanation to the extent that it has passed the check, and on these added errors GNN-LEX reaches an accuracy that is not significantly different without an LLM at all.

\begin{table}[t]
\caption{LLM variants and the two explainers on the harder copy errors under the rule matcher, with how often claims and splits survive the perturbation check.}
\label{tab:hard_llm}
\setlength{\tabcolsep}{3pt}
\begin{tabular}{l ccc ccc}
\toprule
 & \multicolumn{3}{c}{One field (\%)} & \multicolumn{3}{c}{Several fields (\%)} \\
\cmidrule(lr){2-4}\cmidrule(lr){5-7}
Variant & Exact & Claims & Split & Exact & Claims & Split \\
\midrule
\multicolumn{7}{l}{\textit{gpt-6.1-sol}} \\
\quad LLM alone & 98.3 & 83.1 & 74.0 & 84.7 & 37.5 & 64.7 \\
\quad With verification & 85.7 & 95.4 & 94.8 & 58.7 & 91.8 & 90.6 \\
\quad Full agent & 80.7 & 98.0 & 96.5 & 48.0 & 98.9 & 88.8 \\
\multicolumn{7}{l}{\textit{gpt-oss-120b}} \\
\quad LLM alone & 42.7 & 50.3 & 59.9 & 29.3 & 32.9 & 56.7 \\
\quad Full agent & 65.7 & 96.5 & 98.1 & 39.3 & 93.7 & 97.4 \\
\multicolumn{7}{l}{\textit{No LLM}} \\
\quad GNN-LEX & 89.3 & n/a & n/a & 59.3 & n/a & n/a \\
\quad LEX-CF, counted & 77.0 & n/a & n/a & 52.0 & n/a & n/a \\
\bottomrule
\end{tabular}
\end{table}

\textbf{On harder copy errors the LLM groups best and explains least.} Table~\ref{tab:hard_llm} repeats the comparison on all 450 overwrite cases under the rule matcher. Given the records alone, gpt-6.1-sol recovers 98.3\% of the single field cases and 84.7\% of the several field cases, significantly ahead of GNN-LEX in both. Its explanations do not keep up. When several fields were overwritten, only 37.5\% of its claims hold and hiding its cited values reproduces 64.7\% of its splits. Verification raises the share of claims that hold above 90\% but lowers exact recovery to 85.7\% and 58.7\%, and the full agent to 80.7\% and 48.0\%, all significantly below the LLM alone. Most of the cases that verification loses end with the entity kept whole, because the LLM found no values whose removal splits it. For the open model, which we ran alone and as the full agent only, the full agent helps by 23 points on single fields, a significant gain, and by 10 points on several fields, which is not significant after correction. An accurate grouping without a verified cause therefore remains a hypothesis for the steward rather than an explanation of the merge.

\begin{table*}[t]
\caption{The matcher's own over-merges and the control entities of the harder settings, with exact recovery of the over-merges on the left and how often a control entity is split on the right.}
\label{tab:natural_real}
\setlength{\tabcolsep}{3pt}
\begin{tabular}{l cccc cccc}
\toprule
 & \multicolumn{4}{c}{Exact recovery of over-merges (\%)} & \multicolumn{4}{c}{Correct entities split (\%)} \\
\cmidrule(lr){2-5}\cmidrule(lr){6-9}
Method & syn-orgs rule & syn-orgs learned & Cora & MusicBrainz & syn-orgs rule & syn-orgs learned & Cora & MusicBrainz \\
\midrule
Cases & 300 & 81 & 9 & 105 & 300 & 300 & 17 & 166 \\
One-record entity in it & 274 & 74 & 3 & 72 & & & & \\
\midrule
GNN-LEX & 7.0 & 3.7 & 22.2 & 28.6 & 0.3 & 0.0 & 5.9 & 0.0 \\
LEX-CF, counted & 7.0 & 4.9 & 22.2 & 26.7 & 0.3 & 0.0 & 0.0 & 0.0 \\
LEX-CF, queried & 7.0 & 3.7 & 22.2 & 28.6 & 0.3 & 0.0 & 0.0 & 0.0 \\
LEX-CF, equal links & 6.3 & 3.7 & 22.2 & 21.9 & 0.3 & 0.0 & 0.0 & 0.0 \\
GNN re-matching & 48.7 & 28.4 & 11.1 & 72.4 & 2.3 & 3.7 & 23.5 & 10.8 \\
Louvain & 5.7 & 4.9 & 11.1 & 26.7 & 1.7 & 5.3 & 11.8 & 0.0 \\
Graph bridges & 35.3 & 63.0 & 11.1 & 38.1 & 2.3 & 3.0 & 0.0 & 3.6 \\
\midrule
Counted, other cases & 80.8 & 57.1 & 33.3 & 84.8 & -- & -- & -- & -- \\
GNN-LEX, other cases & 80.8 & 42.9 & 33.3 & 90.9 & -- & -- & -- & -- \\
Counted, weakest cut & 43.3 & 69.1 & 33.3 & 61.9 & -- & -- & -- & -- \\
\bottomrule
\end{tabular}
\end{table*}

\textbf{The matcher's own over-merges mostly hide one record.} Table~\ref{tab:natural_real} shows that all explainers recover few of the over-merges that the matcher produces by itself. In most of them one true entity is a single record, in 274 of the 300 syn-orgs cases under the rule matcher and in 72 of the 105 MusicBrainz cases, and in syn-orgs that record usually shares its address with the other entity, so it looks like a record of the larger entity with missing fields. A cut that sets such a record apart crosses all its links, so its conductance is one and never falls below the threshold. On the other over-merges, where every true entity has at least two records, counted LEX-CF recovers between 33\% and 85\% and GNN-LEX between 33\% and 91\%, on only 26, 7, 6 and 33 such cases in the four settings. Re-matching with GNN scores and removing graph bridges do separate some single records, and they pay for it by splitting correct entities in Table~\ref{tab:natural_real} or missing seeded ones in Table~\ref{tab:settings}. Even where LEX-CF does not split, its weakest counted cut, forced past the threshold and size limit and not checked, separates the true entities in 33\% to 69\% of all these over-merges, which a steward can act on.

\begin{figure}[t]
\centering
\includegraphics[width=\columnwidth]{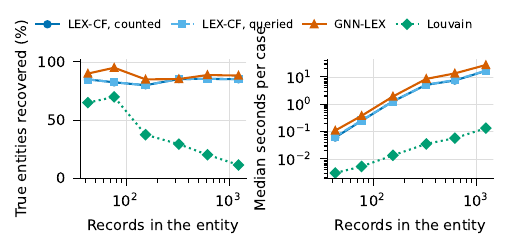}
\caption{Large over-merges built from chained copy errors, with the share of true entities that each method returns exactly and its running time, against the number of records.}
\Description{Two line charts with the number of records on a logarithmic axis. On the left, counted LEX-CF, queried LEX-CF and GNN-LEX stay between 80 and 95 percent of true entities recovered from 40 to 1,200 records, while Louvain falls from 65 to 12 percent. On the right, median seconds per case rise from under a tenth of a second to about 17 seconds for LEX-CF and 27 seconds for GNN-LEX, and stay below a second for Louvain.}
\label{fig:scale}
\end{figure}

\textbf{Both explainers are fast on the cases above.} Table~\ref{tab:cost} shows that counted LEX-CF takes a median of at most 9 milliseconds per seeded case in the harder settings and GNN-LEX at most 74 milliseconds on a laptop CPU, and that counted LEX-CF needs as many matcher calls as building the link graph and no more.

\textbf{Most true entities are still recovered in entities of over a thousand records.} Figure~\ref{fig:scale} shows the large over-merges, from about 40 records and two true entities to about 1,200 records and 64 true entities. Counted LEX-CF returns between 80\% and 86\% of the true entities exactly at every size, measured per true entity rather than per whole case, cites the copied value of between 85\% and 95\% of the copy errors, and hiding its cited values reproduces every split it proposes. GNN-LEX returns between 85\% and 95\% of the true entities, but the share of its splits that hiding its cited values reproduces falls from 80\% at 40 records to none from 600 records on. Louvain falls from 65\% to 12\%. For a case of 1,200 records, counted LEX-CF needs a median of 17 seconds and 15,000 matcher calls, against 760,000 calls to compare all pairs, and the queried weight needs 15 times as many calls for exactly the same splits in every case. Running time follows the number of links rather than records, and this case has about as many links as the much larger MusicBrainz over-merge that we describe in the next paragraph.

The largest MusicBrainz over-merge holds 5,269 records of 2,366 true entities, two thirds of which have one or two records. Counted LEX-CF splits it into 152 parts in 10 seconds with 183,000 matcher calls, against 13.9 million to compare all pairs, but returns only 68 of the true entities exactly, and hiding its cited values does not reproduce its split. Its cuts keep at least two records on each side, which rules out the 959 entities of one record, and it also misses most of the larger ones. Such an over-merge of many tiny entities needs explanations that set single records apart from the rest.

\begin{figure}[t]
\centering
\begin{tikzpicture}[font=\scriptsize, yscale=0.86,
  rc/.style={draw, rounded corners=2pt, fill=#1, align=left, inner sep=2pt, text width=2.7cm, minimum height=0.5cm},
  lk/.style={gray!60, line width=0.5pt}]
\node[rc=blue!12] (c1) at (0,1.9) {6364 BannerElk, Charlotte, tax and DUNS};
\node[rc=blue!12] (c2) at (0,1.15) {6364 BannerElk, own phones};
\node[rc=blue!12] (c3) at (0,0.4) {6364, Charlotte, own phones, tax and DUNS};
\node[rc=blue!25, draw=red!70!black, thick] (c4) at (0,-0.6) {no address, own phones, tax and DUNS, \textbf{phone 474-5627}};
\foreach \n/\y/\t in {w1/2.1/{408 7th, Warren, phone 474-5627}, w2/1.3/{408 7th, Warren, phone 474-5627 and another}, w3/0.5/{408 7th, Warren, phone 474-5627 and another}, w4/-0.3/{408 7th, Warren, phone 474-5627 and another}, w5/-1.1/{no address, phone 474-5627 and another}}
  \node[rc=orange!15] (\n) at (4.4,\y) {\t};
\node[rc=orange!15] (w6) at (4.4,-1.8) {408, Warren, tax and DUNS};
\draw[lk] (c1.west) to[bend right=25] (c2.west) (c2.west) to[bend right=25] (c3.west) (c3.west) to[bend right=25] (c4.west);
\draw[lk] (w1.east) to[bend left=25] (w2.east) (w2.east) to[bend left=25] (w3.east) (w3.east) to[bend left=25] (w4.east) (w4.east) to[bend left=25] (w5.east) (w5.east) to[bend left=25] (w6.east);
\foreach \w in {w1,w2,w3,w4,w5} \draw[red!70!black, thick] (c4.east) -- (\w.west);
\node[align=center, text width=7.5cm] at (2.2,-2.45) {Hiding phone 474-5627 on the highlighted record separates the two firms};
\end{tikzpicture}
\caption{A seeded over-merge from the test split. One record of a firm in Charlotte received a phone number of a firm in Warren, and the explainers name that value as the single cause of the merge.}
\Description{Four records of a Charlotte firm on the left and six records of a Warren firm on the right. Red lines join one highlighted Charlotte record to five Warren records that share phone 474-5627.}
\label{fig:example}
\end{figure}
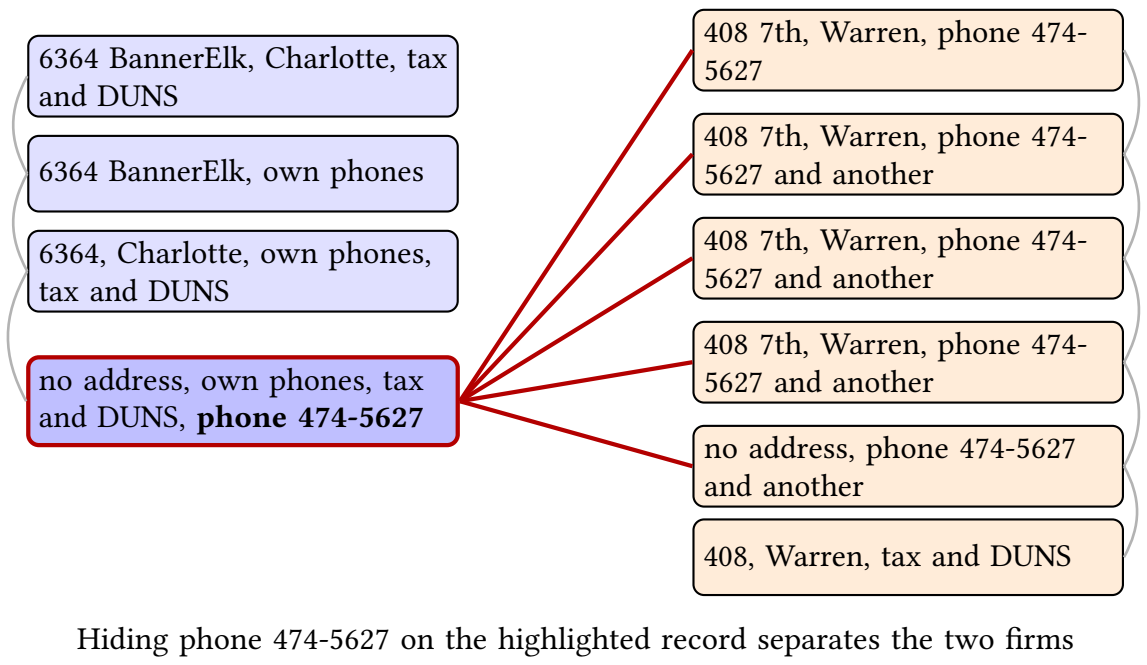

\textbf{A worked example.} Figure~\ref{fig:example} shows a seeded case in which a record of a firm in Charlotte received a phone number of a firm in Warren. The matcher linked the copied record to every Warren record that holds that number, so the two firms became one entity. Both explainers cut exactly those links and cite the copied phone value, and hiding it from the matcher separates the two firms. The steward sees one value and one record to correct rather than an entity of ten records to inspect one record at a time.

\textbf{The benchmarks leave some questions open.} Seeded errors show how the explainers behave when the cause of a merge is known, rather than how often each kind of error occurs in production. Our large over-merges are chained from copy errors as well, and the largest MusicBrainz over-merge, an over-merge of thousands of entities of at most five records, shows that cuts cannot set single records apart. MusicBrainz has generated duplicates. We do not compare explanations with the smallest possible ones or run cluster repair methods such as TransClean and GraphCR, a hidden value explains a merge without showing that it is wrong, and our check cannot replay an LLM matcher whose decisions depend on the growing cluster \cite{han2026profileaccretion}. Both matchers are simple models that every explainer can query thousands of times, and a modern matcher such as Ditto \cite{li2020ditto} may weigh evidence differently. We have not measured how much time an explanation saves a steward, which needs a study with stewards in a production matching system.

\section{Conclusion}
We explain large entities in entity matching through cuts that name the shared values holding an entity together, verified by hiding them from the matcher. Counting agreeing fields is the most robust explainer across our matchers, datasets and copy errors, and recovers most true entities in our largest over-merges, though not in an over-merge of thousands of tiny entities. A graph neural network is the most accurate on the data it was designed for but transfers poorly. A strong LLM groups records best but cites only part of its evidence, and checking its claims makes the values it cites reproduce its splits, at some cost in accuracy. The matcher's own over-merges remain hard to recover, and further work should explain when the records alone cannot settle a merge. Cuts cannot set a single record apart, the most common form of these over-merges, and a study with data stewards should measure how much time a checked explanation saves them when they decide whether to unlink the records of a large entity in a production system.

\clearpage
\bibliographystyle{ACM-Reference-Format}
\bibliography{lex}

\end{document}